\pdfoutput=1
\documentclass{article}

\PassOptionsToPackage{numbers,sort&compress}{natbib}
\usepackage[main,final]{neurips_2026}

\usepackage[utf8]{inputenc}
\usepackage[T1]{fontenc}
\usepackage{hyperref}
\usepackage{url}
\usepackage{booktabs}
\usepackage{amsfonts}
\usepackage{nicefrac}
\usepackage{microtype}
\usepackage{xcolor}
\usepackage{graphicx}
\usepackage{subcaption}
\usepackage{multirow}
\usepackage{amsmath}
\usepackage{amssymb}
\usepackage{mathtools}
\usepackage{algorithm}
\usepackage{algorithmic}
\setcitestyle{numbers,square,comma,sort&compress}

\title{SF-DST: Adapting Vision-Language Models for Anomaly Detection via Asymmetric Modulation and A-LoRA}

\author{%
  Zhipeng Wang \qquad Xiaofei Li \qquad Dong Zhao \qquad Yonghong Song\thanks{Corresponding author.} \\
  School of Software Engineering, Xi'an Jiaotong University, Xi'an, China \\
  \texttt{\{wangzp2333, lxf0714, zhaodong\}@stu.xjtu.edu.cn}, \texttt{songyh@xjtu.edu.cn}
}

\begin{document}
\maketitle
\begin{abstract}
    Vision-Language Models (VLMs) show great potential for Industrial Anomaly Detection (IAD) but often overlook subtle high-frequency defects due to their semantic bias. Additionally, adapting them with only normal training images risks rank collapse of the low-rank adaptation subspace. To address these issues, we propose a unified framework termed SF-DST. First, we design \textbf{S}patial-\textbf{F}requency \textbf{D}ual-\textbf{S}tream \textbf{T}ransformer, which explicitly captures intra-patch details via a parallel, patch-aligned discrete cosine transform branch. It incorporates Asymmetric Cross-Modal Modulation (ACMM), in which spatial semantics act as a context gate that selectively injects spectral residuals through a zero-initialized gate, substantially mitigating the texture blindness of VLM encoders. Second, Anomaly-Aware LoRA (A-LoRA) enforces orthogonal regularization on the adaptation subspace while optimizing a hypersphere-based objective. Spectral diagnostics confirm that A-LoRA keeps the adaptation subspace well-conditioned: it triples the effective rank of the weight update over vanilla LoRA, doubles that of the learned feature covariance, and better preserves the pre-trained representation. Experiments on MVTec-AD, VisA and MMAD show that A-LoRA outperforms five PEFT alternatives including DoRA under an identical backbone and objective, and that SF-DST is competitive with strong specialist detectors, achieving the best VisA image-level AUROC among protocol-matched methods, while additionally providing language-based defect understanding that vision-only detectors cannot offer.
\end{abstract}

\section{Introduction}
Industrial Anomaly Detection (IAD) is essential for intelligent manufacturing, aiming to identify rare defects among a vast majority of normal samples \citep{Bergmann_2019_CVPR, 10.1007/978-3-031-20056-4_23}. Traditional methods often lack scalability as they require training from scratch for each category \citep{roth2022towards}. Recently, Large Vision-Language Models (VLMs) have shown great potential for IAD due to their robust pre-trained representations \citep{radford2021learning, zhu2025internvl3}. Methods like WinCLIP \citep{jeong2023winclip} and AnomalyGPT \citep{gu2024anomalygpt} leverage these general priors to enable few-shot or zero-shot detection. However, directly applying these generic models to industrial tasks faces significant architectural and optimization challenges.

The first challenge is the Semantic-Detail Paradox. Generic encoders prioritize semantic stability, effectively acting as low-pass filters that suppress high-frequency noise \citep{dosovitskiy2020image}. However, industrial anomalies (e.g., microscopic scratches) are often high-frequency signals. Consequently, standard VLMs suffer from texture blindness. The second challenge is rank collapse during adaptation. In the one-class data setting, no real anomaly is observed during training; even when pseudo-anomalies are synthesized from the normal images themselves, the supervision remains narrow and highly redundant. Under this regime, parameter-efficient tuning methods like LoRA \citep{hu2022lora} tend to degenerate into a redundant low-rank subspace \citep{aghajanyan2021intrinsic}: we observe that the columns of the LoRA up-projection progressively align during training, and naive LoRA even \emph{degrades} a strong frozen VLM backbone (Table~\ref{tab:ablation_studies}).

To address these issues, we propose Spatial-Frequency Dual-Stream Transformer (SF-DST). Recognizing the importance of spectral cues, we add a parallel branch for spectral analysis. Specifically, we design Asymmetric Cross-Modal Modulation (ACMM). This mechanism uses the spatial semantics of the VLM as a context gate to selectively retrieve intra-patch high-frequency details from the Discrete Cosine Transform (DCT) domain. ACMM substantially mitigates the texture blindness of the backbone without disrupting its pre-trained semantic features.

For robust optimization, we introduce Anomaly-Aware LoRA (A-LoRA). Unlike standard fine-tuning, A-LoRA imposes Orthogonal Regularization on the adaptation matrices. This constraint keeps the low-rank subspace well-conditioned and counteracts feature collapse \citep{bansal2018can}. Additionally, we adopt the hypersphere objective of Deep SVDD \citep{ruff2018deep}, which pulls normal samples towards a compact center while pushing pseudo-anomalies synthesized from normal images \citep{li2021cutpaste} away, carving out a precise decision boundary in the feature space.

The main contributions of our work are summarized as
follows:
\begin{itemize}
    \item We propose Spatial-Frequency Dual-Stream Transformer (SF-DST), a framework tailored for adapting VLMs to industrial anomaly detection. Its Asymmetric Cross-Modal Modulation (ACMM) injects patch-aligned spectral residuals into the semantic stream; the gain is largest on texture categories (+3.8 I-AUROC), directly targeting the texture blindness of generic encoders.
    \item We introduce Anomaly-Aware LoRA (A-LoRA) for stable one-class adaptation. Spectral diagnostics show that vanilla LoRA collapses to an effectively near-rank-5 update at nominal rank 16, whereas A-LoRA triples the effective rank, reduces basis coherence by an order of magnitude, and better preserves the pre-trained representation.
    \item Under an identical backbone and objective, A-LoRA outperforms five PEFT alternatives including DoRA, PiSSA and AdaLoRA, with a stable ordering across random seeds. SF-DST is competitive with strong specialist detectors on MVTec-AD and VisA, achieving the best VisA image-level AUROC among protocol-matched methods and improving PRO over HVQ-Trans by 3.6/6.9 points, while also supporting MMAD-style multimodal defect understanding.
\end{itemize}

\section{Related Works}
\subsection{Frequency-Domain Learning in Vision Transformers}
While Vision Transformers (ViTs) have achieved remarkable success in global semantic understanding, they often exhibit a low-frequency bias, filtering out high-frequency texture details essential for identifying subtle anomalies \citep{ijcai2025p1017}. In contrast to the spatial domain, the frequency domain naturally segregates structural semantics (low-frequency) from textural details and noise (high-frequency). Early deep frequency methods utilized Fast Fourier Transform (FFT) for global spectral analysis \citep{qi2025sfnet}. For instance, recent deepfake detection frameworks leverage FFT to capture GAN-induced spectral artifacts invisible in the RGB space \citep{rozhbayani2025fusing}. However, global FFT lacks local spatial awareness. To address this, block-wise Discrete Cosine Transform (DCT) has emerged as a potent alternative, offering high energy compaction and real-valued coefficients compatible with standard attention mechanisms \citep{haboub2025dct}. Several studies have integrated DCT into CNNs for channel attention or compression artifact reduction. In the context of ViTs, FreqCross \citep{yang2025freqcross} and FMSI \citep{luo2025frequency} proposed dual-branch architectures fusing spatial and frequency features. However, these methods typically employ symmetric fusion or simple concatenation. Our method instead uses an asymmetric configuration in which spatial semantic tokens query the patch-aligned DCT tokens, and the retrieved spectral residual is injected through a zero-initialized gate, guiding the model towards semantically improbable high-frequency signals (e.g., scratches on a smooth surface) rather than generic texture.
\subsection{Large Multimodal Models for Anomaly Detection}
The paradigm of Industrial Anomaly Detection (IAD) is shifting from training specialist models from scratch to adapting foundational Large Multimodal Models (LMMs). Models like CLIP enabled zero-shot IAD via text-prompting, as demonstrated by WinCLIP \citep{jeong2023winclip} and AnomalyCLIP \citep{zhou2023anomalyclip}, which define normality through compositional prompt ensembles. More recently, AnomalyGPT \citep{gu2024anomalygpt} and Myriad \citep{li2023myriad} integrated Large Language Models (LLMs) with vision encoders to enable conversational anomaly localization. Despite their versatility, these generalist models suffer from the domain gap: their pre-training on web-scale natural images does not generalize well to the microscopic defects and specific lighting conditions of industrial settings \citep{gong2025fe}. In parallel, vision-only detectors built on DINOv2 features, such as AnomalyDINO \citep{damm2025anomalydino} and Dinomaly \citep{guo2025dinomaly}, achieve strong anomaly scores and maps but provide no language interface for describing or reasoning about defects. Furthermore, full fine-tuning of LMMs is computationally prohibitive and induces substantial drift from the pre-trained representation (Sec.~\ref{sec:mechanism}). Our approach retains the robust semantic backbone of InternVL3 while injecting domain-specific industrial priors through a lightweight, frequency-aware adapter, striking a balance between generalizability and precision.
\subsection{Parameter-Efficient Fine-Tuning and Orthogonal Adaptation}
To adapt large models with minimal overhead, Parameter-Efficient Fine-Tuning (PEFT) techniques like Low-Rank Adaptation (LoRA) \citep{hu2022lora} have become standard. LoRA freezes pre-trained weights and injects trainable low-rank matrices; subsequent variants improve its capacity and stability through adaptive rank allocation (AdaLoRA \citep{zhang2023adalora}), principal-subspace initialization (PiSSA \citep{meng2024pissa}), or magnitude--direction decomposition (DoRA \citep{liu2024dora}). However, in the One-Class Anomaly Detection (OC-AD) setting, where only normal samples are available during training, the adapted features are prone to dimensional collapse, a phenomenon studied in self-supervised learning through covariance and spectral diagnostics \citep{jing2022understanding, bardes2022vicreg}. To mitigate this, recent works in continual learning have proposed orthogonal regularization. O-LoRA \citep{wang2023orthogonal} and OPLoRA \citep{xiong2025oplora} enforce orthogonality between learnable subspaces and pre-trained subspaces to preserve prior knowledge. Building on this foundation, our A-LoRA introduces Anomaly-Aware Orthogonal Regularization. Unlike standard continual learning, our constraint acts on the adaptation basis itself and is specifically designed to prevent the normal-class manifold from collapsing into a trivial solution, ensuring that the feature space remains sufficiently high-dimensional to differentiate anomalies while adapting to the target distribution via prototype contrastive learning \citep{lu2024learning} and synthetic anomaly generation (e.g., CutPaste \citep{li2021cutpaste}).

\begin{figure*}[t]
    \centering
    \includegraphics[width=\textwidth]{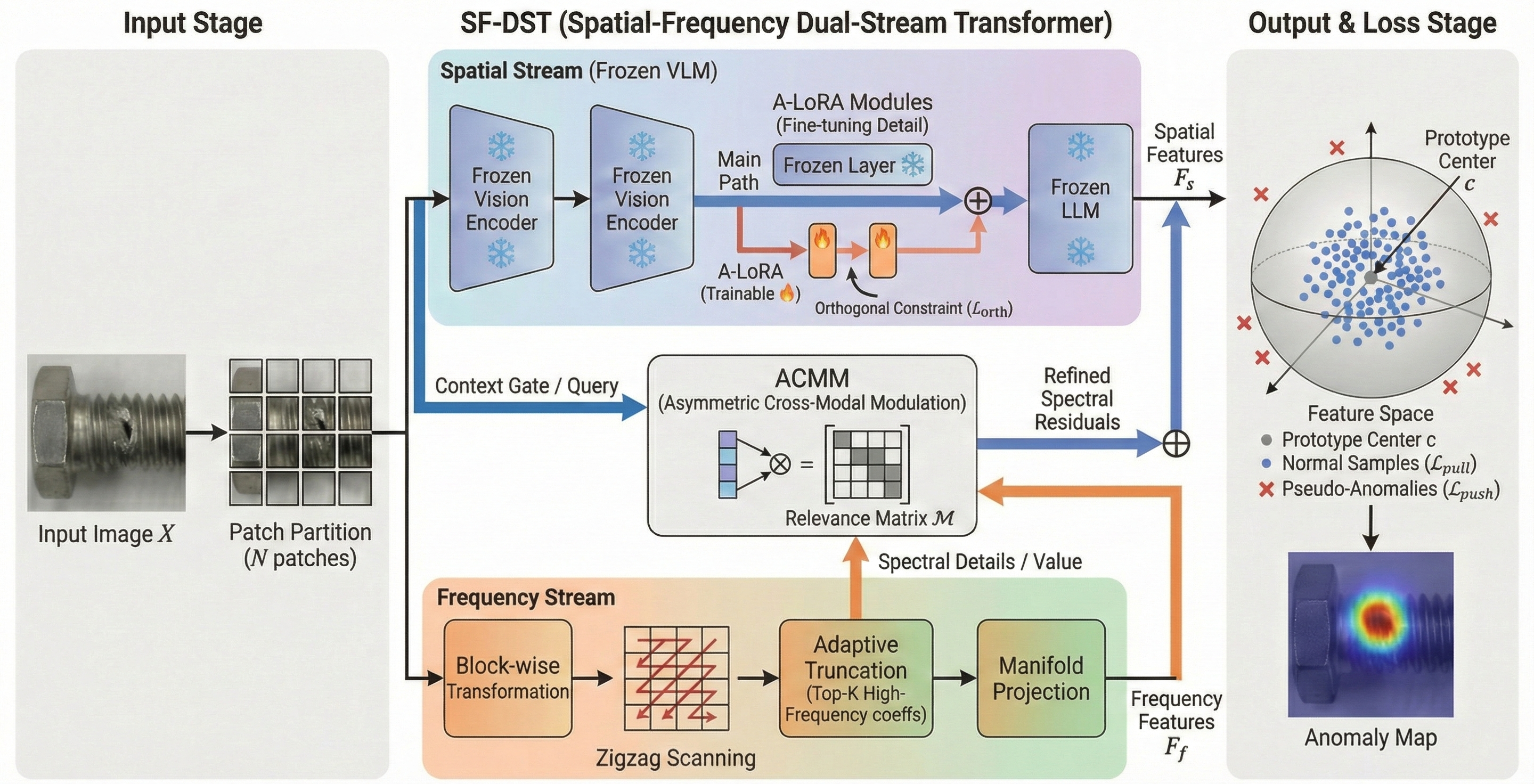}
    \caption{Overview of our SF-DST. We employ a dual-stream architecture to capture both spatial semantics and high-frequency details. The ACMM module fuses these streams by selectively injecting spectral residuals into the frozen backbone. For adaptation, A-LoRA applies orthogonal regularization ($\mathcal{L}_{orth}$) to prevent rank collapse, optimizing a hypersphere-based decision boundary.}
    \label{fig:overall}
\end{figure*}

\section{Methodology}
\subsection{Spatial-Frequency Dual-Stream Transformer}
\label{sec:sfdst}
The design inspiration for SF-DST stems from the dual characteristics of Image Forensics and the human visual system. When identifying objects, humans focus on both the overall shape of the object (spatial semantics) and are highly sensitive to sudden changes in local textures (frequency domain anomalies). Therefore, we designed a dual-stream architecture comprising spatial and frequency domains.

\subsubsection{Spatial Stream}
To extract robust high-level semantic representations from input images, the Spatial Stream leverages the pre-trained visual encoder of InternVL3-8B \citep{zhu2025internvl3}. Given an input image $X \in \mathbb{R}^{B \times C \times H \times W}$, we first flatten it into a sequence of $N$ fixed-size patches $X_p \in \mathbb{R}^{B \times N \times (P^2 \cdot C)}$, where $P$ denotes the patch size. These patches are initially processed through the Frozen Vision Encoder $\Phi_{ViT}$ to extract visual tokens. Crucially, to benefit from the advanced semantic alignment capabilities of Large Multimodal Models, these visual tokens are subsequently projected and fed into the Frozen LLM component. The final spatial features $F_s \in \mathbb{R}^{B \times N \times D}$ are derived from the output embeddings of the LLM layers, ensuring that the feature map maintains rich semantic context while preserving spatial correspondence,
where $D$ represents the hidden dimension. Crucially, distinct from standard classification paradigms that rely on the global [CLS] token, our approach strictly retains the sequence of patch tokens and discards the [CLS] token. This design choice is motivated by the requirement of industrial anomaly detection to preserve dense, localized spatial semantics, ensuring that the feature map $\mathbf{F}_{s}$ maintains a one-to-one spatial correspondence with the original image grid for subsequent pixel-aligned anomaly localization.
\subsubsection{Frequency Stream}
To explicitly capture fine-grained textural anomalies that are typically filtered out by the low-pass spectral bias of standard Vision Transformers, we design a Frequency Stream operating in the discrete cosine domain. This branch processes visual signals through a pipeline of block-wise transformation, spectral filtering, and manifold projection. Since the spatial stream emits one token per $P \times P$ patch, all structure interior to a patch is compressed into a single descriptor; the patch grid thus acts as the effective resolution limit of the semantic pathway. The frequency stream is deliberately aligned to the same grid, so that every non-DC coefficient it retains describes intra-patch structure above this limit, making the two streams complementary rather than redundant.

\textbf{Block-wise Spectral Transformation}. Unlike global frequency analyses which lose local spatial context, we adopt a patch-aligned strategy. Let the input image be partitioned into non-overlapping patches $\mathcal{P}_{i,j} \in \mathbb{R}^{P \times P \times C}$, corresponding to the spatial grid coordinates $(i, j)$. For each channel $c$, we apply the 2D Discrete Cosine Transform (DCT-II) to decouple the spatial intensity into spectral coefficients. The frequency map $\mathcal{D}^{(i,j)}_c(u, v)$ is computed as:
\begin{equation}
    \begin{aligned}
        \mathcal{D}^{(i,j)}_c(u, v) & = \alpha_u \alpha_v \sum_{x=0}^{P-1} \sum_{y=0}^{P-1} \mathcal{P}^{(i,j)}_c(x, y)     \\
                                    & \cdot \cos\left[\frac{\pi u(2x+1)}{2P}\right] \cos\left[\frac{\pi v(2y+1)}{2P}\right]
    \end{aligned}
\end{equation}
where $u, v \in \{0, \dots, P-1\}$ denote the horizontal and vertical frequency indices, and $\alpha$ serves as the orthogonal normalization factor. This transformation concentrates the signal energy into the upper-left corner (low-frequency) of the spectral block, while high-frequency textures and noise are distributed towards the bottom-right.

\textbf{Energy Compaction and Adaptive Truncation}. To translate the 2D spectral grid into a learnable sequence while preserving the frequency hierarchy, we employ a Zigzag Scanning operator $\mathcal{Z}(\cdot)$. This operator traverses the spectrum from the DC component (0,0) to the highest frequency $(P-1, P-1)$ along the anti-diagonals, flattening the matrix into a 1D vector ordered by spectral energy density. Critically, to mitigate the interference of extreme high-frequency sensor noise and reduce computational redundancy, we introduce a spectral truncation mechanism. We retain only the top-$K$ coefficients from the zigzag sequence, denoted as vector $\mathbf{z}^{(i,j)}_c \in \mathbb{R}^{K}$. Together with the residual injection of Sec.~\ref{sec:acmm}, this yields a two-sided, band-pass contribution of the frequency branch: truncation sets the upper cutoff by discarding the noise-dominated spectral tail, while the lower band is already carried by $\mathbf{F}_s$ (the DC term is, up to normalization, the patch mean retained by the tokenizer), so the branch has no incentive to re-inject it:
\begin{equation}
    \mathbf{z}^{(i,j)}_c = \text{Trunc}_K \left( \mathcal{Z} \left( \mathcal{D}^{(i,j)}_c \right) \right)
\end{equation}
\textbf{Manifold Projection and Alignment}. The raw spectral coefficients $\mathbf{z}^{(i,j)}$ from all channels are concatenated and projected into the high-dimensional latent space $D$ via a learnable linear transformation $W_f$ and bias $b_f$. Since the block-wise DCT is locally invariant and agnostic to the global position of the patch, we inject a learnable positional embedding $\mathbf{P}_{pos}$ to restore spatial awareness. The final output of the frequency branch, $\mathbf{F}_{f} \in \mathbb{R}^{B \times N \times D}$, is formulated as:
\begin{equation}
    \mathbf{F}_{f}^{(i,j)} = \text{ReLU}\left( W_f \cdot \underset{c}{\text{Concat}}(\mathbf{z}^{(i,j)}_c) + b_f \right) + \mathbf{P}_{pos}^{(i,j)}
\end{equation}
\subsection{Asymmetric Cross-Modal Modulation}
\label{sec:acmm}
While the spatial stream provides a stable semantic anchor, the frequency stream offers a rich but noisy reservoir of high-frequency details. Direct fusion often leads to feature contamination, where irrelevant background noise from the spectral domain corrupts the semantic manifold. To address this, we propose Asymmetric Cross-Modal Modulation (ACMM). ACMM builds on the cross-attention operator, but formulates the fusion as a conditional feature modulation process with three deliberate design choices: (i) \emph{asymmetry}, where only the spatial$\rightarrow$frequency direction is instantiated, so spatial semantics act as a context gate; (ii) \emph{residual injection} rather than replacement, so the spectral pathway can only perturb the semantic manifold; and (iii) a \emph{zero-initialized gate}, so fusion starts as the identity on $\mathbf{F}_s$. Each choice is load-bearing: symmetric cross-attention over the same streams reaches only 97.2/96.8 versus 98.3/97.5 for ACMM (Table~\ref{tab:fusion_ablation}).

Let $\mathbf{F}_s \in \mathbb{R}^{N \times D}$ denote the semantic context from the spatial stream and $\mathbf{F}_f \in \mathbb{R}^{N \times D}$ be the candidate spectral details. We first project them into a shared interaction subspace to measure their local compatibility. We define a Relevance Matrix $\mathcal{M} \in \mathbb{R}^{N \times N}$, which quantifies the necessity of supplementing the $i$-th spatial location with the $j$-th spectral component:
\begin{equation}
    \mathcal{M}_{i,j} = \frac{\exp\left( (\mathbf{F}_s \mathbf{W}_{ctx})_i \cdot (\mathbf{F}_f \mathbf{W}_{g})_j^\top / \tau \right)}{\sum_{k=1}^N \exp\left( (\mathbf{F}_s \mathbf{W}_{ctx})_i \cdot (\mathbf{F}_f \mathbf{W}_{g})_k^\top / \tau \right)}
\end{equation}

Here, $\mathbf{W}_{ctx}$ transforms the spatial features into a context vector, while $\mathbf{W}_{g}$ extracts a gating signal from the frequency domain. $\tau$ is a temperature parameter controlling the sharpness of the selection. Rather than pooling the two streams symmetrically, $\mathcal{M}_{i,j}$ here functions as a semantic filter: it suppresses spectral noise that is semantically inconsistent with the current object part (e.g., texture variations in the background should be ignored). Based on this filtering mechanism, we synthesize the Refined Spectral Residual $\mathbf{R}_{f}$:
\begin{equation}
    \mathbf{R}_{f} = \mathcal{M} \cdot (\mathbf{F}_f \mathbf{W}_{inj})
\end{equation}
where $\mathbf{W}_{inj}$ prepares the spectral features for injection. Finally, we fuse the information using a learnable adaptive scaling strategy. Rather than overwriting the spatial semantics, we treat the refined spectral information as a perturbative correction term added to the semantic backbone:
\begin{equation}
    \mathbf{F}_{out} = \text{LayerNorm}\left( \mathbf{F}_s + \gamma \cdot \mathbf{R}_{f} \right)
\end{equation}
The scalar $\gamma$ is initialized to 0, ensuring the optimization trajectory starts from the robust pre-trained semantic manifold and progressively injects high-frequency texture cues only when they reduce the anomaly detection loss. This design effectively avoids the semantic degradation often caused by introducing heterogeneous frequency features.

\subsection{Anomaly-Aware Low-Rank Adaptation}
\label{sec:alora}
Standard full-parameter fine-tuning of large-scale VLMs (e.g., InternVL3) on small industrial datasets causes substantial drift from the pre-trained representation, and naive low-rank adaptation is unstable when only normal samples are available. To address this, we propose Anomaly-Aware Low-Rank Adaptation (A-LoRA), a mechanism that introduces a lightweight, orthogonally constrained adaptation subspace to fine-tune the feature manifold specifically for anomaly discrimination.
\subsubsection{Orthogonally Constrained Subspace Projection}
We freeze the pre-trained weights $W_0 \in \mathbb{R}^{d \times k}$ of the backbone and inject trainable low-rank matrices to approximate the weight updates $\Delta W = \mathbf{B}\mathbf{A}$, where $\mathbf{B} \in \mathbb{R}^{d \times r}$ and $\mathbf{A} \in \mathbb{R}^{r \times k}$ ($r \ll d$). While standard LoRA is parameter-efficient, in a one-class setting the adaptation matrices suffer from rank collapse, where the columns of $\mathbf{B}$ progressively align into redundant directions during training (Sec.~\ref{sec:mechanism}), failing to capture the diverse intra-class variance of normal samples. To enforce the learning of a distinct and informative basis for the adaptation subspace, we impose an Orthogonal Regularization explicitly on the up-projection matrix $\mathbf{B}$. This constraint ensures that the basis vectors of the learned subspace remain mutually orthogonal and normalized:
\begin{equation}
    \mathcal{L}_{orth} = \left\| \mathbf{B}^\top \mathbf{B} - \mathbf{I} \right\|_F^2
\end{equation}
where $\|\cdot\|_F$ denotes the Frobenius norm. Minimizing $\mathcal{L}_{orth}$ keeps the adaptation subspace well-conditioned, so that all $r$ directions of the low-rank bottleneck remain available for anomaly discrimination. It also acts as an anti-degeneracy device for the hypersphere objective below: a pull-only objective admits the trivial constant map, the \emph{hypersphere collapse} of Deep SVDD \citep{ruff2018deep}, and constraining the adaptation basis counteracts this degeneracy on the adapter rather than on the network.
\subsubsection{Hypersphere Metric Learning and Optimization}
To strictly orient the adapted feature manifold towards anomaly detection, we employ the hypersphere objective of Deep SVDD \citep{ruff2018deep}. We model the distribution of normal features as a compact hypersphere centered at a learnable prototype vector $\mathbf{c} \in \mathbb{R}^D$.

\textbf{Prototype Estimation via Momentum}. To avoid optimization instability caused by a randomly initialized center, we update the prototype $\mathbf{c}$ using a momentum-based moving average strategy. At iteration $t$, let $\bar{\mathbf{z}}^{(t)}_{nor}$ be the mean feature of the current mini-batch of normal samples. The center is updated as:
\begin{equation}
    \mathbf{c}^{(t)} \leftarrow \mu \cdot \mathbf{c}^{(t-1)} + (1 - \mu) \cdot \bar{\mathbf{z}}^{(t)}_{nor}
\end{equation}
where $\mu$ is a momentum coefficient. This ensures that the center $\mathbf{c}$ stably tracks the global mean of the normal data distribution.

\textbf{Overall Training Objective}. The total optimization objective is designed to enforce Compactness for normal samples and Separability for anomalies. We generate synthetic pseudo-anomalies ($x_{anom}$) from normal samples ($x_{nor}$) using CutPaste \citep{li2021cutpaste}. They are synthesized online at a 1:1 ratio, one per normal image and re-sampled at every iteration, and are built solely from normal patches, so no real defect is observed at any point; this follows the standard one-class IAD protocol and keeps the pull and push terms on a common scale. The total loss function $\mathcal{L}_{total}$ is formulated as a weighted sum of three components:
\begin{equation}
    \mathcal{L}_{total} = \mathcal{L}_{pull}(x_{nor}) + \mathcal{L}_{push}(x_{anom}) + \lambda \cdot \mathcal{L}_{orth}
\end{equation}

\begin{itemize}
    \item $\mathcal{L}_{pull}$: Minimizes the cosine distance between normal samples and the prototype $\mathbf{c}$ to condense the normal manifold:
          \begin{equation}
              \mathcal{L}_{pull} = \frac{1}{N} \sum_{i=1}^{N} \left( 1 - \frac{f(x_{nor}^{(i)}) \cdot \mathbf{c}}{\|f(x_{nor}^{(i)})\| \|\mathbf{c}\|} \right)
          \end{equation}
    \item $\mathcal{L}_{push}$: Penalizes pseudo-anomalies that fall within a safety margin $\xi$ of the center, effectively pushing them outside the normal boundary:
          \begin{equation}
              \mathcal{L}_{push} = \frac{1}{M} \sum_{j=1}^{M} \max\left( 0, \xi - \left( 1 - \frac{f(x_{anom}^{(j)}) \cdot \mathbf{c}}{\|f(x_{anom}^{(j)})\| \|\mathbf{c}\|} \right) \right)
          \end{equation}
\end{itemize}
By jointly optimizing these terms, A-LoRA carves out a precise, spherical decision boundary in the high-dimensional space, where the orthogonal constraint $\mathcal{L}_{orth}$ ensures the geometric integrity of the adaptation, and the metric losses $\mathcal{L}_{pull/push}$ enforce semantic discriminability.

\section{Experiments}
\subsection{Experimental Setups}
\textbf{Datasets.} We evaluate our proposed method on two widely recognized benchmarks for industrial anomaly detection: MVTec AD and VisA. Additionally, to comprehensively evaluate the performance of multimodal large models in anomaly detection, we also assessed our approach on the MMAD dataset. (1) MVTec-AD \citep{Bergmann_2019_CVPR} consists of 15 categories, including 5 distinct texture types (e.g., carpet, grid) and 10 object types (e.g., bottle, transistor), containing a total of 5,354 distinct high-resolution images. It serves as the primary testbed for verifying the model's ability to handle both structural and textural anomalies. (2) VisA \citep{10.1007/978-3-031-20056-4_23} includes 12 subsets with complex structures and multiple objects in single views, posing a greater challenge for anomaly localization and data-hungry adaptation. (3) MMAD \citep{jiang2025mmad} comprises 8,366 industrial images spanning 38 product categories and 244 defect types, generating 39,672 multiple-choice questions to establish the most comprehensive MLLM capability benchmark in the industrial sector.

\textbf{Evaluation Metrics.} For a comprehensive evaluation, we adopt widely used metrics following prior works. For anomaly detection, we report image-level AUROC (I-AUROC). For anomaly localization, we employ pixel-level AUROC (P-AUROC), and Area Under the Per-Region-Overlap Curve (PRO). As for MMAD dataset, we follow the evaluation metrics outlined in the original paper \citep{jiang2025mmad}.

\textbf{Implementation Details.} We use the pre-trained InternVL3-8B as the backbone, i.e., the same variant reported as a baseline in Table~\ref{tab:detail_MMAD_result}, so that the comparison against the unadapted backbone is like-for-like. Input images are resized to $512 \times 512$. The patch size $P$ is set to 16. We retain the top $K=128$ spectral coefficients after Zigzag scanning. The rank of A-LoRA is set to $r=16$, and the orthogonality weight $\lambda$ is set to $0.1$. The learning rate is set to $10^{-4}$, and the margin $\xi$ of the push loss is set to 0.5. Pseudo-anomalies are synthesized online at a 1:1 ratio (Sec.~\ref{sec:alora}). Following the reporting practice of the compared baselines, benchmark tables report single runs; the central adaptation comparison is additionally repeated over three seeds (Table~\ref{tab:peft}).

\subsection{Experimental Results}
We report results across few-shot IAD, unsupervised IAD, and MMAD. Extended analyses are presented in the Appendix: detailed MMAD scores and qualitative examples (Appendix~\ref{sec:additional_results}), fusion ablations, hyperparameter sensitivity, efficiency and robustness (Appendix~\ref{sec:additional_analyses}), and the full mechanism diagnostics (Appendix~\ref{sec:mechanism_appendix}).

\textbf{Few-shot IAD Results.} Few-shot IAD is challenging because it targets unseen products with only a handful of normal exemplars. We compare against PatchCore \citep{roth2022towards}, WinCLIP \citep{jeong2023winclip}, KAG-prompt \citep{tao2025kernel}, AnomalyGPT \citep{gu2024anomalygpt}, PromptAD \citep{li2024promptad}, and IIPAD \citep{lvone}. As shown in Table~\ref{tab:FS-IAD_results}, SF-DST achieves the best or second-best image-level and pixel-level AUROC in 11 of the 12 settings across 1/2/4-shot on MVTec-AD and VisA, confirming strong few-shot transfer.

\begin{table*}[t]
    \centering
    \caption{Few-shot IAD result on MVTec-AD and VisA datasets. Each cell reports image-level (left) and pixel-level (right) AUROC (in \%). The best and second-best results are respectively marked in bold and underlined.}
    \label{tab:FS-IAD_results}
    \begin{tabular}{lcccccc}
        \toprule
        \multirow{2}{*}{\textbf{Method}} & \multicolumn{3}{c}{\textbf{MVTec-AD}} & \multicolumn{3}{c}{\textbf{VisA}}                                                                                                                                       \\
        \cmidrule(lr){2-4} \cmidrule(lr){5-7}
                                         & \textbf{1-shot}                       & \textbf{2-shot}                    & \textbf{4-shot}                 & \textbf{1-shot}                 & \textbf{2-shot}              & \textbf{4-shot}                 \\
        \midrule
        PatchCore                        & 83.4, 92.0                            & 86.3, 93.3                         & 88.8, 94.3                      & 79.9, 95.4                      & 81.6, 96.1                   & 85.3, 96.8                      \\
        WinCLIP                          & 93.1, 95.2                            & 94.4, 96.0                         & 95.2, 96.2                      & 83.8, 96.4                      & 84.6, 96.8                   & 87.3, 97.2                      \\
        PromptAD                         & 86.3, 91.8                            & 89.2, 92.2                         & 90.6, 92.4                      & 80.8, 96.3                      & 84.3, 96.9                   & 85.7, 97.2                      \\
        KAG-prompt                       & \underline{95.8}, \underline{96.2}    & \textbf{96.6}, \underline{96.5}    & \underline{97.1}, 96.7          & \textbf{91.6}, \underline{97.0} & \textbf{92.7}, \textbf{97.4} & \underline{93.3}, \textbf{97.7} \\
        AnomalyGPT                       & 94.1, 95.3                            & 95.5, 95.6                         & 96.3, 96.2                      & 87.4, 96.2                      & \underline{88.6}, 96.4       & 90.6, 96.7                      \\
        IIPAD                            & 94.2, \textbf{96.4}                   & 95.7, \textbf{96.7}                & 96.1, \textbf{97.0}             & 85.4, 96.9                      & 86.7, \underline{97.2}       & 88.3, \underline{97.4}          \\
        \midrule
        \textbf{Ours}                    & \textbf{96.2}, \textbf{96.4}          & \underline{96.5}, \underline{96.5} & \textbf{97.4}, \underline{96.9} & \underline{91.4}, \textbf{97.1} & \textbf{92.7}, \textbf{97.4} & \textbf{93.4}, 97.3             \\
        \bottomrule
    \end{tabular}
\end{table*}

\textbf{Unsupervised IAD Results.} We further compare with UniAD \citep{you2022unified}, DiAD \citep{he2024diffusion}, GLAD \citep{yao2024glad}, and HVQ-Trans \citep{lu2023hierarchical}. SF-DST reaches 98.3/97.5 (I-AUROC/P-AUROC) on MVTec-AD and 93.7/98.4 on VisA (Table~\ref{tab:unsupervised-IAD_results}). Among protocol-matched methods, it achieves the best VisA image-level AUROC ($+2.4$ over HVQ-Trans) and improves PRO over HVQ-Trans by $3.6$ and $6.9$ points on the two benchmarks, remaining within $1$ point of GLAD on PRO. For context, we also list the published results of the recent DINOv2-based vision-only detectors AnomalyDINO \citep{damm2025anomalydino} and Dinomaly \citep{guo2025dinomaly}, whose training and reference-set protocols differ from ours. These detectors produce anomaly scores and maps only, whereas SF-DST retains a language pathway and is directly evaluated on MMAD below, a task that pure detectors cannot address.

\begin{table}[ht]
    \centering
    \caption{Unsupervised IAD results on MVTec-AD and VisA datasets. The best and second-best results among protocol-matched methods are respectively marked in bold and underlined. $^\dagger$DINOv2-based vision-only detectors with different training/reference protocols (AnomalyDINO: full-shot, $672$ resolution); published results are listed for context and excluded from ranking.}
    \label{tab:unsupervised-IAD_results}
    \begin{tabular}{c|c|c|c|c}
        \hline
        \multirow{2}{*}{\textbf{Benchmark}} & \multirow{2}{*}{\textbf{Method}} & \textbf{Image-level} & \multicolumn{2}{c}{\textbf{Pixel-level}}                    \\
        \cline{3-5}
                                            &                                  & \textbf{AU-ROC}      & \textbf{AU-ROC}                          & \textbf{PRO}     \\
        \hline
        \multirow{8}{*}{MVTec-AD}           & WinCLIP                          & 95.2                 & 96.2                                     & -                \\
                                            & UniAD                            & 96.5                 & 96.8                                     & 90.7             \\
                                            & DiAD                             & 97.2                 & 96.8                                     & 90.7             \\
                                            & GLAD                             & 97.5                 & \underline{97.3}                         & \textbf{95.2}    \\
                                            & HVQ-Trans                        & \underline{98.0}     & \underline{97.3}                         & 91.4             \\
                                            & Ours                             & \textbf{98.3}        & \textbf{97.5}                            & \underline{95.0} \\
        \cline{2-5}
                                            & AnomalyDINO$^\dagger$            & 99.5                 & 98.2                                     & 95.0             \\
                                            & Dinomaly$^\dagger$               & 99.6                 & 98.4                                     & 94.8             \\
        \hline
        \multirow{8}{*}{VisA}               & WinCLIP                          & 78.1                 & 79.6                                     & 56.8             \\
                                            & UniAD                            & 88.8                 & 96.2                                     & 85.5             \\
                                            & DiAD                             & 86.8                 & 96.0                                     & 75.2             \\
                                            & GLAD                             & 90.1                 & 97.4                                     & \textbf{94.1}    \\
                                            & HVQ-Trans                        & \underline{91.3}     & \textbf{98.5}                            & 86.3             \\
                                            & Ours                             & \textbf{93.7}        & \underline{98.4}                         & \underline{93.2} \\
        \cline{2-5}
                                            & AnomalyDINO$^\dagger$            & 97.6                 & 98.8                                     & 96.1             \\
                                            & Dinomaly$^\dagger$               & 98.7                 & 98.7                                     & 94.5             \\
        \hline
    \end{tabular}
\end{table}

\textbf{MMAD Dataset Results.}
\begin{figure}[htbp]
    \centering
    \includegraphics[width=0.8\linewidth]{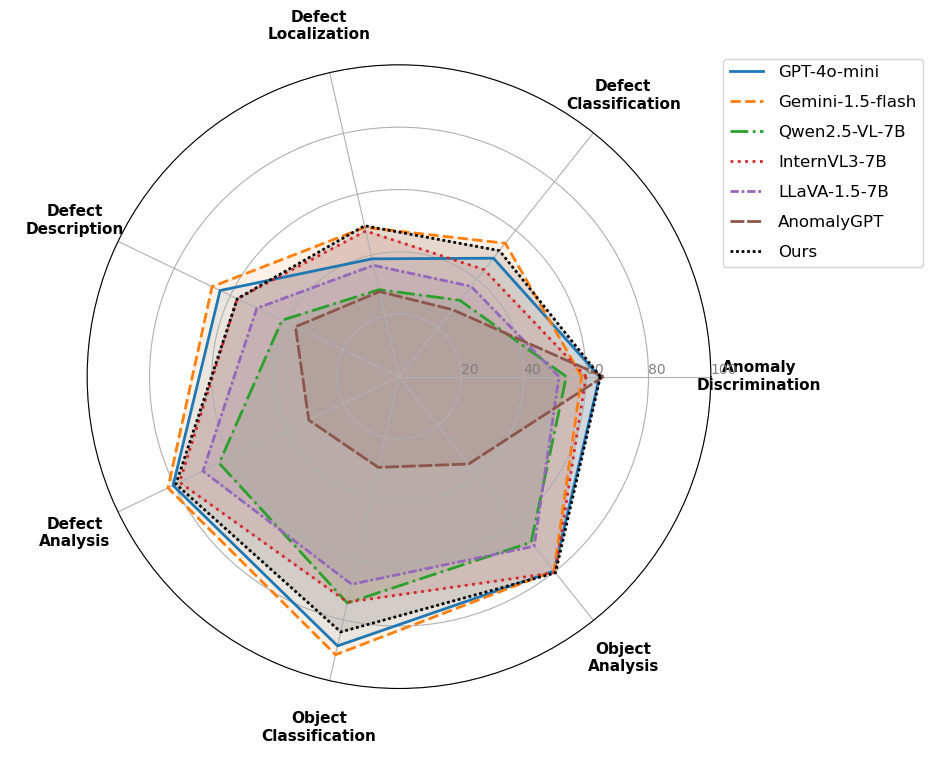}
    \caption{Radar chart comparing our proposed method with six representative VLMs on MMAD dataset.}
    \label{fig:MMAD_result}
\end{figure}
We compare against mainstream VLMs on MMAD \citep{jiang2025mmad} (Fig.~\ref{fig:MMAD_result}; per-task scores in Appendix Table~\ref{tab:detail_MMAD_result}). SF-DST improves over its own InternVL3-8B backbone on six of the seven subtasks, with large gains in anomaly discrimination ($+4.6$), defect classification ($+7.8$) and object classification ($+9.8$). It achieves the best defect localization and object analysis scores among all compared models, including the much larger closed-source GPT-4o-mini \citep{hurst2024gpt} and Gemini-1.5-flash \citep{team2024gemini}, and ranks second in anomaly discrimination and defect classification. The remaining gap to closed-source systems lies mainly in defect description and object classification.

\textbf{Qualitative Comparison.} Qualitative examples on MVTec-AD and VisA are shown in Appendix Fig.~\ref{fig:qualitative_result}. The method handles both subtle texture anomalies and large structural defects, consistent with the texture-category gains of the frequency stream (Sec.~\ref{sec:mechanism}).

\subsection{Ablation Studies}
\textbf{Component ablation.} Table~\ref{tab:ablation_studies} yields three observations. (1) The frequency stream and ACMM improve the frozen model from 94.9/94.0 to 96.3/96.1. (2) Naive LoRA \emph{degrades} the strong VLM backbone, both without ($94.9 \rightarrow 94.5$) and with ($96.3 \rightarrow 95.5$) the frequency stream, which is precisely the failure mode A-LoRA targets. (3) A-LoRA reverses this degradation in both cases, and its benefit is amplified by the frequency stream: $+1.2$ I-AUROC over the frozen model without it versus $+2.0$ with it, reaching 98.3/97.5.

\begin{table}[ht]
    \centering
    \caption{Ablation studies on MVTec-AD using AUROC. Abbreviations: SF-DST (Spatial-Frequency Dual-Stream Transformer), ACMM (Asymmetric Cross-Modal Modulation), OPLoRA (Orthogonal Projection LoRA), A-LoRA (Anomaly-Aware LoRA).}
    \label{tab:ablation_studies}
    \begin{tabular}{c|c|c|c}
        \hline
        \textbf{SF-DST} & \textbf{ACMM} & \textbf{Adaptation Strategy} & \textbf{Results}     \\
        \hline
        -               & -             & -                            & 94.9 / 94.0          \\
        -               & -             & LoRA                         & 94.5 / 93.9          \\
        -               & -             & \textbf{A-LoRA}              & 96.1 / 95.8          \\
        \hline
        \checkmark      & -             & None                         & 95.9 / 95.3          \\
        \checkmark      & \checkmark    & None                         & 96.3 / 96.1          \\
        \hline
        \checkmark      & \checkmark    & LoRA                         & 95.5 / 95.7          \\
        \checkmark      & \checkmark    & OPLoRA                       & 96.0 / 95.9          \\
        \checkmark      & \checkmark    & \textbf{A-LoRA}              & \textbf{98.3 / 97.5} \\
        \hline
    \end{tabular}
\end{table}

\textbf{Comparison with PEFT methods.} Table~\ref{tab:peft} compares A-LoRA with five PEFT methods. All adapters share the full SF-DST architecture, backbone, input resolution, training budget and the hypersphere + CutPaste objective, so differences isolate the adaptation parameterization rather than the objective. A-LoRA outperforms the strongest alternative, DoRA, by $+0.9$ I-AUROC and vanilla LoRA by $+2.8$, and the ordering is stable over three seeds with the lowest variance for A-LoRA. Notably, adapters with a better-conditioned update perform better: across the six adapters, I-AUROC follows the effective rank of $\Delta W$ almost monotonically (Spearman $\rho = 0.94$), which motivates the mechanism analysis below.

\begin{table}[ht]
    \centering
    \caption{Comparison of adaptation strategies on MVTec-AD under an identical SF-DST architecture, backbone, resolution, training budget and objective. $\mathrm{erank}(\Delta W)$ is the effective rank \citep{roy2007effective} of the update at nominal rank $r=16$, averaged over adapted layers. The last column reports mean $\pm$ std of I-AUROC over three seeds.}
    \label{tab:peft}
    \begin{tabular}{lcccc}
        \toprule
        \textbf{Adaptation}      & \textbf{I-AUROC} & \textbf{P-AUROC} &  {\boldmath $\mathrm{erank}(\Delta W)\uparrow$}  &  \textbf{I-AUROC (3 seeds)} \\
        \midrule
        None (frozen)            & 96.3             & 96.1             & -                                  & -                          \\
        LoRA \citep{hu2022lora}  & 95.5             & 95.7             & 4.8                                & 95.4 $\pm$ 0.3             \\
        AdaLoRA \citep{zhang2023adalora} & 96.8     & 96.4             & 9.5                                & -                          \\
        PiSSA \citep{meng2024pissa} & 97.0          & 96.6             & 11.8                               & -                          \\
        DoRA \citep{liu2024dora} & \underline{97.4} & \underline{97.0} & \underline{12.2}                   & 97.3 $\pm$ 0.3             \\
        OPLoRA \citep{xiong2025oplora} & 96.0       & 95.9             & 10.9                               & -                          \\
        \midrule
        \textbf{A-LoRA (Ours)}   & \textbf{98.3}    & \textbf{97.5}    & \textbf{14.6}                      & \textbf{98.2 $\pm$ 0.2}    \\
        \bottomrule
    \end{tabular}
\end{table}

\subsection{Mechanism Analysis}
\label{sec:mechanism}
\textbf{A-LoRA prevents rank collapse.} We directly examine the geometry of the adaptation subspace and of the learned features (Table~\ref{tab:mechanism}; full results in Appendix~\ref{sec:mechanism_appendix}). At nominal rank 16, the vanilla LoRA update is effectively near-rank-5, with a condition number $\sigma_1/\sigma_{16}$ of 180 and a mean column coherence of 0.42. Collapse is a dynamic process: under vanilla LoRA the orthogonality residual $\|\mathbf{B}^\top\mathbf{B}-\mathbf{I}\|_F$ grows monotonically from 2.1 to 12.7 during training, whereas A-LoRA drives it down to 0.92 and holds it there. A-LoRA reduces both the condition number and the coherence by over an order of magnitude, and the effect propagates to the representation: following DirectCLR and VICReg \citep{jing2022understanding, bardes2022vicreg}, the effective rank of the covariance of $\ell_2$-normalized patch features roughly doubles ($18.6 \rightarrow 39.1$). A-LoRA also better preserves the pre-trained representation, with a linear CKA \citep{kornblith2019similarity} of 0.91 to the frozen InternVL3 features on held-out natural images, versus 0.84 for LoRA and 0.61 for full fine-tuning.

\begin{table}[ht]
    \centering
    \caption{Mechanism diagnostics on MVTec-AD ($r=16$). Full FT: full fine-tuning. Coh.: mean $|\cos|$ between columns of $\mathbf{B}$. $\mathrm{erank}(\mathrm{Cov})$: effective rank of the covariance of $\ell_2$-normalized patch features. CKA: linear CKA between adapted and frozen representations on held-out natural images. Higher is better for $\mathrm{erank}$ and CKA; lower is better for $\sigma_1/\sigma_{16}$, Coh.\ and $\|\mathbf{B}^\top\mathbf{B}-\mathbf{I}\|_F$.}
    \label{tab:mechanism}
    \begin{tabular}{lcccccc}
        \toprule
        \textbf{Method} & {\boldmath $\mathrm{erank}(\Delta W)$} & {\boldmath $\sigma_1/\sigma_{16}$} & \textbf{Coh.} & {\boldmath $\|\mathbf{B}^\top\mathbf{B}-\mathbf{I}\|_F$} & {\boldmath $\mathrm{erank}(\mathrm{Cov})$} & \textbf{CKA} \\
        \midrule
        Full FT             & -                                  & -                                & -                              & -                                                      & -                                      & 0.61                   \\
        LoRA                & 4.8                                & 180.0                            & 0.42                           & 12.7                                                   & 18.6                                   & 0.84                   \\
        OPLoRA              & 10.9                               & 39.8                             & 0.16                           & -                                                      & -                                      & -                      \\
        \textbf{A-LoRA}     & \textbf{14.6}                      & \textbf{8.7}                     & \textbf{0.05}                  & \textbf{0.92}                                          & \textbf{39.1}                          & \textbf{0.91}          \\
        \bottomrule
    \end{tabular}
\end{table}

\textbf{The frequency stream recovers texture cues.} Splitting MVTec-AD into its 5 texture and 10 object categories, adding the frequency stream and ACMM improves I-AUROC by $+3.79$ on textures ($94.72 \rightarrow 98.51$) but by $+1.38$ on objects ($96.81 \rightarrow 98.19$), i.e., the gain concentrates where defects are texture-like. A fixed-capacity band-stop ablation (Appendix~\ref{sec:mechanism_appendix}) further shows that masking the mid-band zigzag coefficients 32--63 causes the largest drop ($-1.44$ I-AUROC), and the truncation sweep exhibits an interior optimum at $K=128$ with degradation on both sides, the signature of the band-pass behavior described in Sec.~\ref{sec:sfdst}.

\paragraph{Limitations and Future Work.}
SF-DST builds on an 8B VLM, so its inference cost (307 ms/image, of which the dual-stream overhead accounts for only 7.7\%) is higher than that of lightweight vision-only detectors; distilling the adapted model into a compact student is a natural next step. Extending the evaluation from public benchmarks to production lines with expert-calibrated operating points is left for future work.

\section{Conclusion}
In this work, we addressed the semantic-detail paradox and rank collapse that hinder VLM adaptation for industrial anomaly detection. We proposed SF-DST, a unified framework combining spectral modeling with orthogonally constrained adaptation. Asymmetric Cross-Modal Modulation (ACMM) injects patch-aligned spectral residuals via context-guided gating, yielding the largest gains on texture defects, while Anomaly-Aware LoRA (A-LoRA) keeps the adaptation subspace well-conditioned, tripling the effective rank of the update and outperforming strong PEFT alternatives such as DoRA. SF-DST is competitive with strong specialist detectors on MVTec-AD and VisA while additionally supporting language-based defect understanding on MMAD. This work underscores the value of integrating physical priors with geometric constraints, paving the way for future research in logical anomaly detection.

\begin{ack}
This work is supported by the National Natural Science Foundation of China under Grant 62350083. The authors declare no competing interests.
\end{ack}

{
    \small
    \bibliographystyle{plainnat}
    \bibliography{icml2026/example_paper}
}

\clearpage
\appendix
\section{Algorithm for Training SF-DST}
\begin{algorithm}[h]
    \caption{Training procedure for SF-DST}
    \label{alg:training}
    \begin{algorithmic}[1]
        \STATE {\bfseries Input:} Training dataset $\mathcal{D}_{train}$ (normal samples), Frozen VLM backbone (Encoder $\Phi_{ViT}$, LLM $\Phi_{LLM}$), Batch size $B$, Learning rate $\eta$, Momentum $\mu$, Margin $\xi$, Hyper-parameters $\lambda, K$.
        \STATE {\bfseries Initialization:}
        \STATE \quad Initialize trainable parameters $\Theta$: ACMM weights ($W_{ctx}, W_{g}, W_{inj}$), Frequency projection ($W_{f}$), A-LORA matrices ($A, B$).
        \STATE \quad Initialize prototype center $c$ using the mean of the first batch features.
        \STATE {\bfseries repeat}
        \STATE \quad Sample a batch of normal images $x_{nor} \sim \mathcal{D}_{train}$.
        \STATE \quad Generate pseudo-anomalies $x_{anom}$ via CutPaste($x_{nor}$).
        \STATE \quad Construct training batch $X = \{x_{nor}, x_{anom}\}$.

        \STATE \quad Extract spatial features: $F_s = \Phi_{LLM}(\Phi_{ViT}(X))$.
        \STATE \quad Compute spectral coefficients: $\mathcal{D} = \text{DCT}(X)$.
        \STATE \quad Adaptive Truncation: $z = \text{Trunc}_K(\text{Zigzag}(\mathcal{D}))$.
        \STATE \quad Extract frequency features: $F_f = \text{ReLU}(W_f \cdot z + b_f) + P_{pos}$.

        \STATE \quad Compute Relevance Matrix $\mathcal{M}$ via Eq. (4).
        \STATE \quad Synthesize refined residuals: $R_f = \mathcal{M} \cdot (F_f W_{inj})$.
        \STATE \quad Fuse features: $F_{out} = \text{LayerNorm}(F_s + \gamma \cdot R_f)$.

        \STATE \quad Apply A-LoRA adaptation to get final embeddings $Z$.
        \STATE \quad Calculate compactness loss $\mathcal{L}_{pull}$ for $x_{nor}$ (Eq. 9).
        \STATE \quad Calculate margin loss $\mathcal{L}_{push}$ for $x_{anom}$ (Eq. 10).
        \STATE \quad Calculate orthogonal regularization $\mathcal{L}_{orth} = \|B^T B - I\|_F^2$.
        \STATE \quad Total objective: $\mathcal{L}_{total} = \mathcal{L}_{pull} + \mathcal{L}_{push} + \lambda \mathcal{L}_{orth}$.

        \STATE \quad Update trainable parameters $\Theta \leftarrow \Theta - \eta \nabla_{\Theta} \mathcal{L}_{total}$.
        \STATE \quad Update prototype center: $c^{(t)} \leftarrow \mu c^{(t-1)} + (1-\mu) \bar{Z}_{nor}^{(t)}$.

        \STATE {\bfseries until} convergence or max iterations reached.
        \STATE {\bfseries Output:} Optimized parameters $\Theta^*$, Prototype center $c^*$.
    \end{algorithmic}
\end{algorithm}

\section{Algorithm for Inference SF-DST}
\begin{algorithm}[htbp]
    \caption{Inference Stage with SF-DST}
    \label{alg:inference}
    \begin{algorithmic}[1]
        \STATE {\bfseries Input:} Test image $x_{test}$, Trained parameters $\Theta^*$, Prototype center $c^*$, Frozen Backbone.
        \STATE {\bfseries Output:} Anomaly Score Map $S_{map}$, Image-level Score $S_{img}$.

        \STATE {\bfseries Procedure:}
        \STATE \quad Get spatial features $F_s$ from frozen VLM.
        \STATE \quad Get frequency features $F_f$ via DCT and projection.

        \STATE \quad Fuse via ACMM: $F_{out} = \text{LayerNorm}(F_s + \gamma \cdot (\mathcal{M} \cdot F_f W_{inj}))$.
        \STATE \quad Adapt features via A-LoRA: $Z = \text{Forward}(F_{out}; \Theta^*)$.

        \STATE \quad Compute pixel-wise cosine distance to center $c^*$:
        \STATE \quad \quad $S_{map}^{(i)} = 1 - \frac{Z^{(i)} \cdot c^*}{\|Z^{(i)}\| \|c^*\|}, \quad \forall i \in \{1, \dots, N\}$
        \STATE \quad Compute image-level score (e.g., max of map):
        \STATE \quad \quad $S_{img} = \max(S_{map})$.
        \STATE {\bfseries Return:} $S_{map}, S_{img}$.
    \end{algorithmic}
\end{algorithm}

\section{Additional Experimental Results}
\label{sec:additional_results}

\subsection{Detailed MMAD Table}
\begin{table}[H]
    \centering
    \caption{Detailed quantitative results of each method on MMAD dataset. Abbreviations: Anomaly Discrimination (AD), Defect Classification (DC), Defect Localization (DL), Defect Description (DD), Defect Analysis (DA), Object Classification (OC), Object Analysis (OA). The best and second-best results are respectively marked in bold and underlined.}
    \label{tab:detail_MMAD_result}
    \begin{tabular}{c|c|cccc|cc}
        \hline
        \multirow{3}{*}{Model} & \multicolumn{1}{c|}{Anomaly} & \multicolumn{4}{c|}{Defect} & \multicolumn{2}{c}{Object}                                                                                 \\
        \cline{2-8}
                               & Discr.                       & Class.                      & Loc.                       & Desc.             & Anal.             & Class.            & Anal.             \\
                               & (AD)                         & (DC)                        & (DL)                       & (DD)              & (DA)              & (OC)              & (OA)              \\
        \hline
        AnomalyGPT             & \textbf{65.57}               & 27.49                       & 27.97                      & 36.86             & 32.11             & 29.84             & 35.82             \\
        LLaVA-1.5-7B           & 51.33                        & 37.04                       & 36.62                      & 50.60             & 69.79             & 68.29             & 69.53             \\
        Qwen2.5-VL-7B          & 53.65                        & 31.33                       & 28.62                      & 41.66             & 63.99             & 74.46             & 67.94             \\
        InternVL3-8B           & 59.97                        & 43.85                       & 47.91                      & 57.60             & 78.10             & 74.18             & \underline{80.37} \\
        GPT-4o-mini            & 64.33                        & 48.58                       & 38.75                      & \underline{63.68} & \underline{80.40} & \underline{88.56} & 79.74             \\
        Gemini-1.5-flash       & 58.58                        & \textbf{54.70}              & \underline{49.10}          & \textbf{66.53}    & \textbf{82.24}    & \textbf{91.47}    & 79.71             \\
        \hline
        Ours                   & \underline{64.57}            & \underline{51.68}           & \textbf{49.62}             & 57.56             & 79.40             & 83.97             & \textbf{80.46}    \\
        \hline
    \end{tabular}
\end{table}

\subsection{Qualitative Comparison}
\begin{figure}[H]
    \centering
    \includegraphics[width=\linewidth]{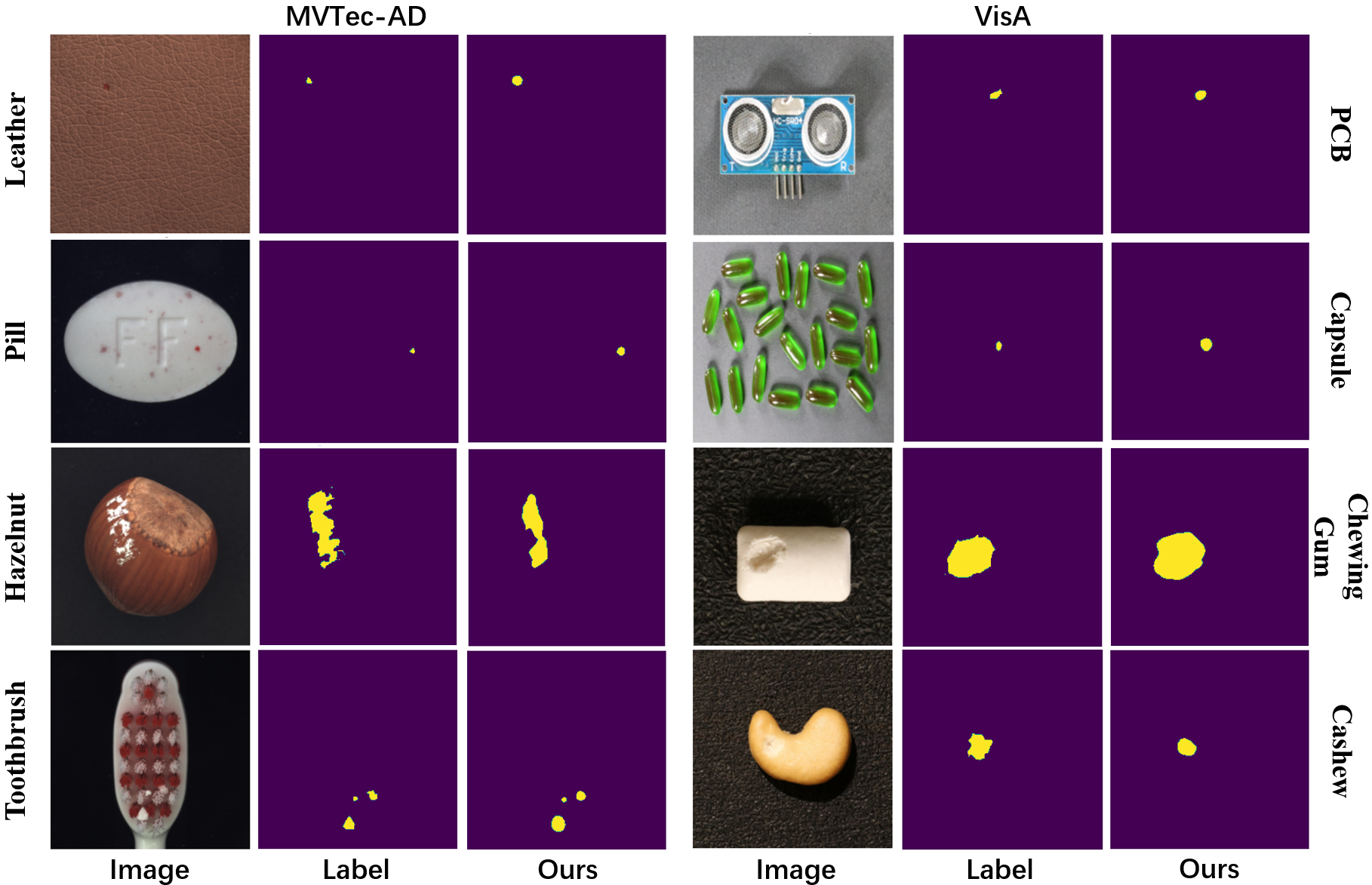}
    \caption{Qualitative results of our method on MVTec-AD and VisA datasets.}
    \label{fig:qualitative_result}
\end{figure}

\section{Additional Analyses}
\label{sec:additional_analyses}

\subsection{ACMM Fusion Baseline Comparison}
\begin{table}[H]
    \centering
    \caption{Ablation on fusion strategies evaluated on MVTec-AD. Symmetric cross-attention is evaluated at a parameter count matched to ACMM.}
    \label{tab:fusion_ablation}
    \begin{tabular}{lcc}
        \toprule
        \textbf{Fusion Strategy}  & \textbf{I-AUROC (\%)} & \textbf{P-AUROC (\%)} \\
        \midrule
        Simple Addition           & 96.5                  & 96.0                  \\
        Concatenation             & 97.0                  & 96.2                  \\
        Symmetric Cross-Attention & 97.2                  & 96.8                  \\
        \midrule
        \textbf{ACMM (Ours)}      & \textbf{98.3}         & \textbf{97.5}         \\
        \bottomrule
    \end{tabular}
\end{table}

\subsection{Sensitivity Analyses}
\begin{table}[H]
    \centering
    \caption{Sensitivity analysis for A-LoRA rank size ($r$) with fixed orthogonal weight $\lambda=0.1$.}
    \label{tab:rank_sensitivity}
    \begin{tabular}{lcc}
        \toprule
        \textbf{Rank Size ($r$)} & \textbf{I-AUROC (\%)} & \textbf{P-AUROC (\%)} \\
        \midrule
        $r=8$                    & 97.9                  & 97.1                  \\
        \textbf{$r=16$ (Ours)}   & \textbf{98.3}         & \textbf{97.5}         \\
        $r=32$                   & 98.2                  & 97.2                  \\
        $r=64$                   & 98.0                  & 96.8                  \\
        \bottomrule
    \end{tabular}
\end{table}

\begin{table}[H]
    \centering
    \caption{Sensitivity analysis for orthogonal weight ($\lambda$) with fixed rank size $r=16$.}
    \label{tab:lambda_sensitivity}
    \begin{tabular}{lcc}
        \toprule
        \textbf{Orthogonal Weight ($\lambda$)} & \textbf{I-AUROC (\%)} & \textbf{P-AUROC (\%)} \\
        \midrule
        $\lambda=0.01$                         & 96.5                  & 95.8                  \\
        $\lambda=0.05$                         & 97.8                  & 96.9                  \\
        \textbf{$\lambda=0.1$ (Ours)}          & \textbf{98.3}         & \textbf{97.5}         \\
        $\lambda=0.2$                          & 98.0                  & 97.2                  \\
        $\lambda=0.5$                          & 97.4                  & 96.5                  \\
        \bottomrule
    \end{tabular}
\end{table}

\begin{table}[H]
    \centering
    \caption{Sensitivity analysis for spectral truncation coefficient ($K$).}
    \label{tab:sensitivity_k}
    \begin{tabular}{lcc}
        \toprule
        \textbf{Truncation Coefficient ($K$)} & \textbf{I-AUROC (\%)} & \textbf{P-AUROC (\%)} \\
        \midrule
        $K=32$                                & 95.2                  & 94.6                  \\
        $K=64$                                & 97.4                  & 96.2                  \\
        \textbf{$K=128$ (Ours)}               & \textbf{98.3}         & \textbf{97.5}         \\
        $K=256$                               & 97.6                  & 96.9                  \\
        \bottomrule
    \end{tabular}
\end{table}

\begin{table}[H]
    \centering
    \caption{Sensitivity analysis for push loss margin ($\xi$).}
    \label{tab:sensitivity_xi}
    \begin{tabular}{lcc}
        \toprule
        \textbf{Margin ($\xi$)}   & \textbf{I-AUROC (\%)} & \textbf{P-AUROC (\%)} \\
        \midrule
        $\xi=0.1$                 & 96.8                  & 96.1                  \\
        $\xi=0.3$                 & 97.7                  & 96.8                  \\
        \textbf{$\xi=0.5$ (Ours)} & \textbf{98.3}         & \textbf{97.5}         \\
        $\xi=0.7$                 & 98.1                  & 97.3                  \\
        $\xi=0.9$                 & 97.3                  & 96.4                  \\
        \bottomrule
    \end{tabular}
\end{table}

\subsection{Efficiency and Robustness Under Domain Shift}

\begin{table}[H]
    \centering
    \caption{Robustness evaluation on VisA under simulated domain shifts, compared with the VLM-based WinCLIP \citep{jeong2023winclip}.}
    \label{tab:robustness_domain_shift}
    \begin{tabular}{llcc}
        \toprule
        \textbf{Scenario}      & \textbf{Method}        & \textbf{I-AUROC} & \textbf{P-AUROC} \\
        \midrule
        Standard VisA          & WinCLIP & 78.1             & 79.6             \\
                               & \textbf{SF-DST (Ours)} & \textbf{93.7}    & \textbf{98.4}    \\
        \midrule
        + Gaussian Noise       & WinCLIP & 65.4             & 68.2             \\
                               & \textbf{SF-DST (Ours)} & \textbf{91.5}    & \textbf{92.2}    \\
        \midrule
        + Brightness Variation & WinCLIP & 68.1             & 72.5             \\
                               & \textbf{SF-DST (Ours)} & \textbf{92.1}    & \textbf{94.6}    \\
        \bottomrule
    \end{tabular}
\end{table}

\subsection{Inference Time Comparison}
\begin{table}[H]
    \centering
    \caption{Inference time and throughput on MVTec-AD test set, with a per-module breakdown of the dual-stream overhead ($22.1$ ms, $7.7\%$ over the frozen backbone).}
    \label{tab:inference_time}
    \begin{tabular}{lcc}
        \toprule
        \textbf{Model}                   & \textbf{Inference Time (ms/img) $\downarrow$} & \textbf{Throughput (FPS) $\uparrow$} \\
        \midrule
        Frozen VLM Backbone (InternVL3-8B) & 284.9                                       & 3.5                                  \\
        \quad + DCT frequency stream      & + 10.7                                      & -                                    \\
        \quad + ACMM                      & + 8.2                                       & -                                    \\
        \quad + Hypersphere scoring       & + 3.2                                       & -                                    \\
        \textbf{SF-DST (Ours)}           & \textbf{307.0}                                & \textbf{3.2}                         \\
        \bottomrule
    \end{tabular}
\end{table}

\subsection{Metric Completeness (AP and F1-max)}

\begin{table}[H]
    \centering
    \caption{Unsupervised IAD results with AP and F1-max in addition to AUROC/PRO.}
    \label{tab:ap_f1_results}
    \begin{tabular}{c|c|c|c|c|c|c}
        \hline
        \multirow{2}{*}{\textbf{Benchmark}} & \multirow{2}{*}{\textbf{Method}} & \textbf{Image-level} & \multicolumn{2}{c|}{\textbf{Pixel-level}} & \multirow{2}{*}{\textbf{AP}} & \multirow{2}{*}{\textbf{F1-max}}        \\
        \cline{3-5}
                                            &                                  & \textbf{AU-ROC}      & \textbf{AU-ROC}                           & \textbf{PRO}                 &                                  &      \\
        \hline
        MVTec-AD                            & Ours                             & 98.3                 & 97.5                                      & 95.0                         & 75.4                             & 77.2 \\
        \hline
        VisA                                & Ours                             & 93.7                 & 98.4                                      & 93.2                         & 71.3                             & 74.9 \\
        \hline
    \end{tabular}
\end{table}

\subsection{Feature-Space Visualization Across Adaptation Strategies}
\begin{figure}[H]
    \centering
    \begin{subfigure}[b]{0.32\textwidth}
        \centering
        \includegraphics[width=\textwidth]{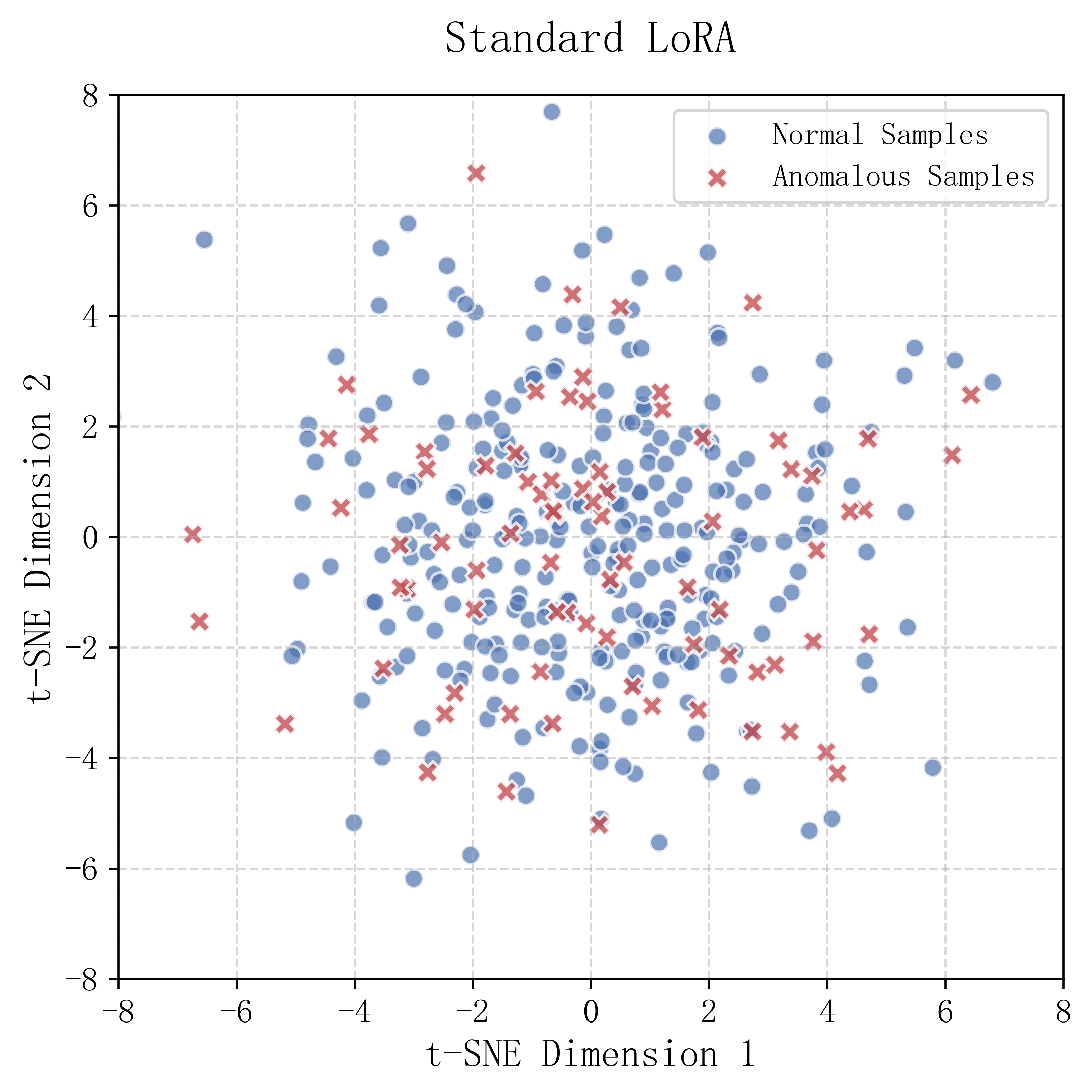}
        \caption{Standard LoRA}
        \label{fig:tsne_standard_lora}
    \end{subfigure}
    \hfill
    \begin{subfigure}[b]{0.32\textwidth}
        \centering
        \includegraphics[width=\textwidth]{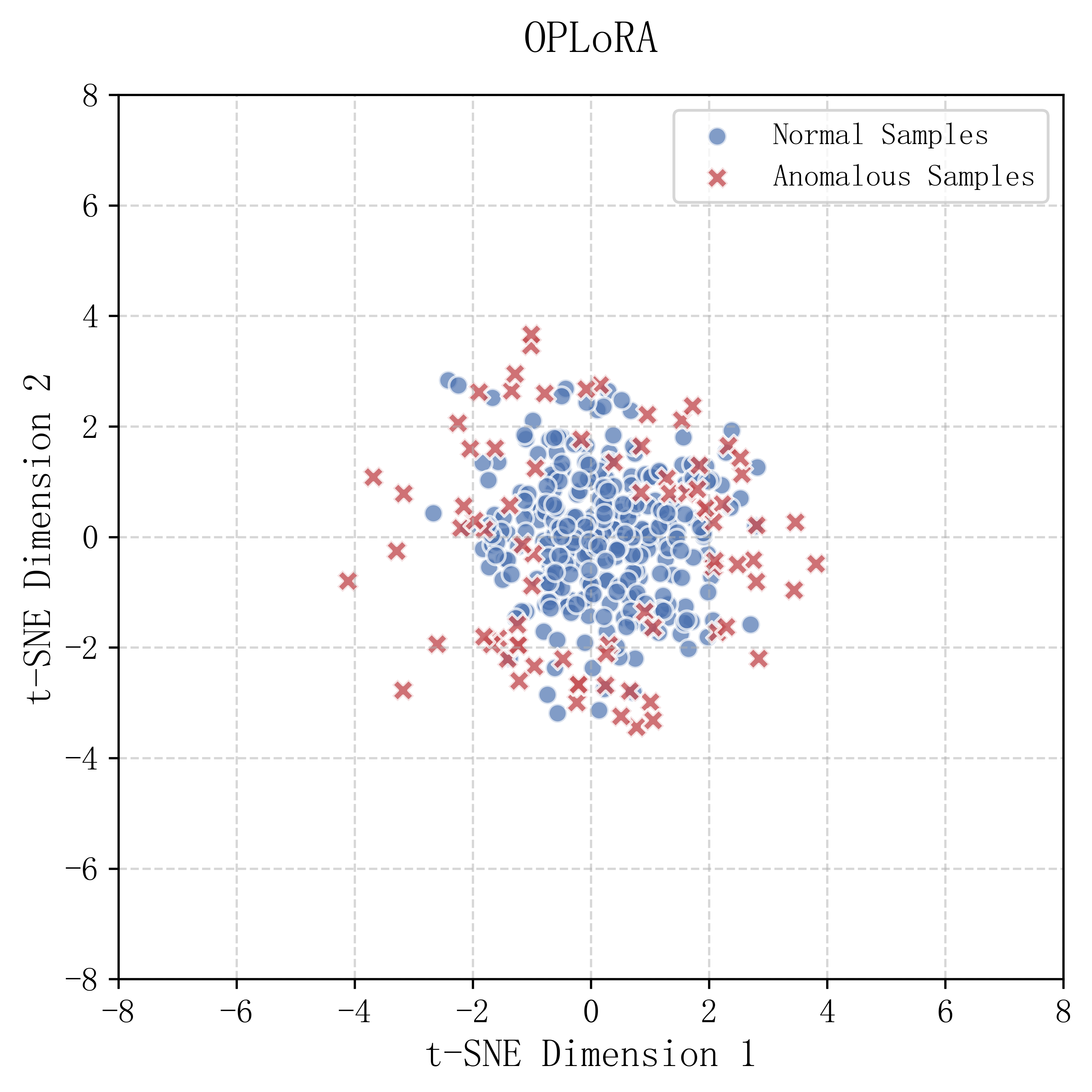}
        \caption{OPLoRA}
        \label{fig:tsne_oplora}
    \end{subfigure}
    \hfill
    \begin{subfigure}[b]{0.32\textwidth}
        \centering
        \includegraphics[width=\textwidth]{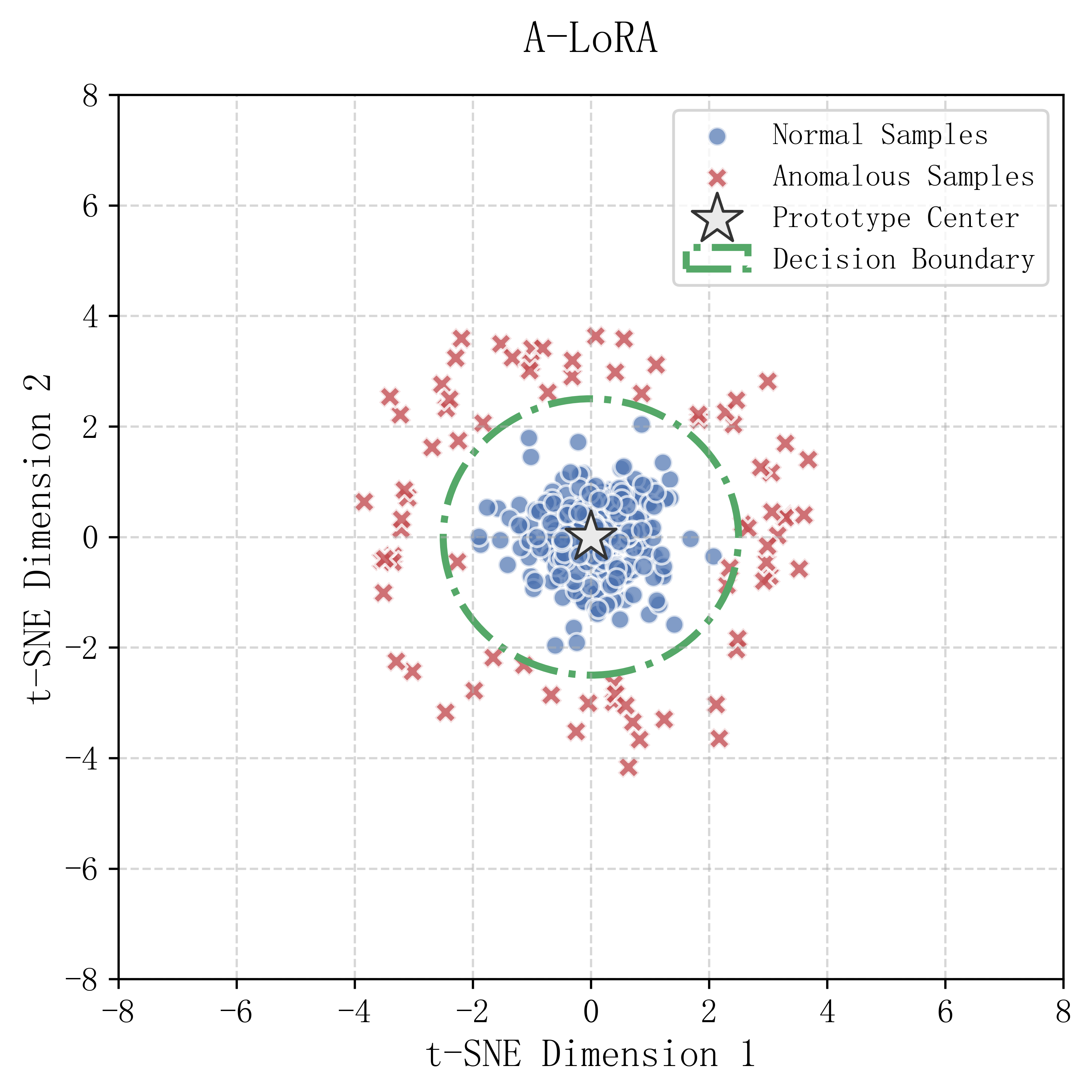}
        \caption{A-LoRA}
        \label{fig:tsne_alora}
    \end{subfigure}
    \caption{t-SNE visualization of the learned feature distributions of normal and anomalous samples under different adaptation strategies.}
    \label{fig:three_images}
\end{figure}

\section{Mechanism Diagnostics and Further Analyses}
\label{sec:mechanism_appendix}

\textbf{Definitions.} For each adapted layer, $\Delta W = \mathbf{B}\mathbf{A}$ with $\mathbf{B} \in \mathbb{R}^{d \times r}$, $\mathbf{A} \in \mathbb{R}^{r \times k}$ and $r=16$. The effective rank \citep{roy2007effective} of a matrix $M$ is $\mathrm{erank}(M) = \exp(-\sum_i p_i \log p_i)$ with $p_i = \sigma_i(M)/\sum_j \sigma_j(M)$, averaged over adapted layers. Feature statistics are computed on the covariance of $\ell_2$-normalized patch features on the MVTec-AD test set, following DirectCLR and VICReg \citep{jing2022understanding, bardes2022vicreg}.

\subsection{Subspace Dynamics and Feature Collapse}
Table~\ref{tab:orth_traj} shows that rank collapse is a dynamic process rather than a property of initialization: under vanilla LoRA the orthogonality residual grows monotonically as the columns of $\mathbf{B}$ progressively align, whereas A-LoRA drives it down within the first epochs and holds it. Table~\ref{tab:feature_cov} shows that the effect propagates to the representation, with A-LoRA roughly doubling every dimensionality statistic of the learned features.

\begin{table}[H]
    \centering
    \caption{Orthogonality residual $\|\mathbf{B}^\top\mathbf{B}-\mathbf{I}\|_F$ during training on MVTec-AD.}
    \label{tab:orth_traj}
    \begin{tabular}{lccccc}
        \toprule
        \textbf{Epoch}  & 1   & 5   & 10   & 20   & final         \\
        \midrule
        Vanilla LoRA    & 2.1 & 5.4 & 8.6  & 11.9 & 12.7          \\
        \textbf{A-LoRA} & 1.8 & 1.2 & 0.96 & 0.91 & \textbf{0.92} \\
        \bottomrule
    \end{tabular}
\end{table}

\begin{table}[H]
    \centering
    \caption{Dimensional collapse of the learned patch features on the MVTec-AD test set.}
    \label{tab:feature_cov}
    \begin{tabular}{lccc}
        \toprule
        \textbf{Method} & $\mathrm{erank}(\mathrm{Cov})\uparrow$ & \textbf{\#Eigenvalues for 95\% variance}$\uparrow$ & \textbf{Mean per-dim. std}$\uparrow$ \\
        \midrule
        Vanilla LoRA    & 18.6                                   & 21                                               & 0.041                                \\
        \textbf{A-LoRA} & \textbf{39.1}                          & \textbf{44}                                      & \textbf{0.079}                       \\
        \bottomrule
    \end{tabular}
\end{table}

\subsection{Preservation of the Pre-trained Representation}
Table~\ref{tab:drift} measures the drift of the adapted representation from the frozen InternVL3-8B representation via linear CKA \citep{kornblith2019similarity} and mean cosine similarity on held-out natural images, together with the MMAD general-object subtasks as a retention probe. A-LoRA drifts the least and retains the highest object-level understanding.

\begin{table}[H]
    \centering
    \caption{Representational drift with respect to the frozen backbone.}
    \label{tab:drift}
    \begin{tabular}{lcccc}
        \toprule
        \textbf{Method}  & \textbf{CKA}$\uparrow$ & \textbf{Mean cosine}$\uparrow$ & \textbf{MMAD OC}$\uparrow$ & \textbf{MMAD OA}$\uparrow$ \\
        \midrule
        Full fine-tuning & 0.61                   & 0.69                           & 76.4                       & 78.1                       \\
        Vanilla LoRA     & 0.84                   & 0.89                           & 79.3                       & 79.8                       \\
        \textbf{A-LoRA}  & \textbf{0.91}          & \textbf{0.95}                  & \textbf{83.97}             & \textbf{80.46}             \\
        \bottomrule
    \end{tabular}
\end{table}

\subsection{Seed Stability}
Table~\ref{tab:seeds} repeats the central adaptation comparison over three seeds. The ordering LoRA $<$ DoRA $<$ A-LoRA is preserved in every case, and A-LoRA exhibits the smallest variance on both metrics.

\begin{table}[H]
    \centering
    \caption{Mean $\pm$ std over three seeds on MVTec-AD.}
    \label{tab:seeds}
    \begin{tabular}{lcc}
        \toprule
        \textbf{Method}  & \textbf{I-AUROC}           & \textbf{P-AUROC}           \\
        \midrule
        Vanilla LoRA     & 95.42 $\pm$ 0.34           & 95.63 $\pm$ 0.27           \\
        DoRA             & 97.28 $\pm$ 0.29           & 96.91 $\pm$ 0.22           \\
        \textbf{A-LoRA}  & \textbf{98.16 $\pm$ 0.21}  & \textbf{97.39 $\pm$ 0.17}  \\
        \bottomrule
    \end{tabular}
\end{table}

\subsection{Frequency-Band Analysis}
With $K=128$ fixed, we divide the retained zigzag coefficients into four contiguous bands and mask one band at a time, without changing the architecture or parameter count (Table~\ref{tab:bandstop}). The mid band (32--63) carries the most defect-relevant information, while removing either edge of the retained range has a smaller effect. Together with the truncation sweep (Table~\ref{tab:sensitivity_k}), where $K=32$ discards defect-bearing intra-patch structure and $K=256$ (the full $P^2$ spectrum, i.e., no truncation) readmits the noise floor, this supports the band-pass behavior of the frequency branch. Table~\ref{tab:texture_object} confirms that the branch primarily contributes patch-internal texture information.

\begin{table}[H]
    \centering
    \caption{Fixed-capacity band-stop ablation on MVTec-AD ($K=128$).}
    \label{tab:bandstop}
    \begin{tabular}{lccc}
        \toprule
        \textbf{Masked zigzag band} & \textbf{I-AUROC} & \textbf{P-AUROC} & $\Delta$\textbf{I-AUROC} \\
        \midrule
        None (full SF-DST)          & 98.3             & 97.5             & -                        \\
        0--31                       & 97.88            & 97.09            & $-0.42$                  \\
        32--63                      & 96.86            & 96.27            & $-1.44$                  \\
        64--95                      & 97.43            & 96.74            & $-0.87$                  \\
        96--127                     & 97.76            & 97.02            & $-0.54$                  \\
        \bottomrule
    \end{tabular}
\end{table}

\begin{table}[H]
    \centering
    \caption{I-AUROC on the 5 texture and 10 object categories of MVTec-AD, without and with the frequency stream and ACMM (both with A-LoRA).}
    \label{tab:texture_object}
    \begin{tabular}{lccc}
        \toprule
        \textbf{Group}      & \textbf{w/o frequency stream} & \textbf{Full SF-DST} & \textbf{Gain}    \\
        \midrule
        Texture categories  & 94.72                         & 98.51                & \textbf{+3.79}   \\
        Object categories   & 96.81                         & 98.19                & +1.38            \\
        \bottomrule
    \end{tabular}
\end{table}

\subsection{Deployment-Oriented Evaluation}
Beyond threshold-free AUROC, Table~\ref{tab:deployment} reports operating-point and stability statistics. The threshold is calibrated on a held-out normal-only split, so no test labels are used to select it, unlike the oracle-thresholded F1-max in Table~\ref{tab:ap_f1_results}. Per-category I-AUROC remains above 91\% on every MVTec-AD category and above 87\% on every VisA category.

\begin{table}[H]
    \centering
    \caption{Deployment-oriented statistics. FPR@95\%TPR and precision/recall are computed on the MVTec-AD test set (1,258 anomalous and 467 normal images, i.e., an anomaly prevalence of 72.9\%); precision depends on this prevalence.}
    \label{tab:deployment}
    \begin{tabular}{lc}
        \toprule
        \textbf{Metric}                                                   & \textbf{Result}         \\
        \midrule
        MVTec-AD FPR@95\%TPR                                              & 8.13\%                  \\
        MVTec-AD precision / recall at the normal-only calibrated threshold & 90.87 / 94.36          \\
        MVTec-AD per-category I-AUROC (min / max / std)                   & 91.43 / 99.91 / 2.24    \\
        VisA per-category I-AUROC (min / max / std)                       & 87.96 / 97.38 / 2.71    \\
        \bottomrule
    \end{tabular}
\end{table}

\subsection{Comparison with DINOv2-based Detectors}
Dinomaly \citep{guo2025dinomaly} and AnomalyDINO \citep{damm2025anomalydino} report strong image-level scores with a lightweight DINOv2 encoder (Table~\ref{tab:unsupervised-IAD_results}). SF-DST is complementary to these detectors: its pixel-level AUROC and PRO are close to theirs on MVTec-AD (97.5 / 95.0 versus 98.2--98.4 / 94.8--95.0), and, because it retains the language pathway of the VLM, it can additionally answer questions about defect type, location, cause and object attributes (Table~\ref{tab:detail_MMAD_result}), which these detectors cannot address at all.

\section{Broader Impacts}
\label{sec:broader_impacts}
SF-DST targets automated visual inspection in manufacturing. Detecting subtle surface defects earlier and more reliably can reduce product recalls, material waste and the safety risks of defective components reaching end users, and the language interface lowers the barrier for inspectors to understand and act on detected defects. As with any automated inspection system, missed defects or false alarms could have downstream costs if the system is deployed without human oversight; we therefore recommend using SF-DST as a decision-support tool with operating thresholds validated on the target production line. Increased automation may also shift the role of human inspectors, which deployment should take into account. The method is trained only on public industrial datasets and involves no personal data.

\section{Licenses of Existing Assets}
\label{sec:licenses}
All assets used in this work are publicly available and are credited to their creators. MVTec-AD \citep{Bergmann_2019_CVPR} is released under the CC BY-NC-SA 4.0 license, which permits non-commercial research use. VisA \citep{10.1007/978-3-031-20056-4_23} is released under the CC BY 4.0 license. MMAD \citep{jiang2025mmad} is provided for research use; its images are drawn from public datasets (MVTec-AD, MVTec LOCO AD, VisA, GoodsAD and DS-MVTec) and remain subject to their respective licenses. The InternVL3 backbone \citep{zhu2025internvl3} is released under the MIT License, and its Qwen2.5 language component is licensed under Apache-2.0. Baseline results are taken from or reproduced according to the cited publications. All assets are used for non-commercial research purposes in accordance with these terms.

\end{document}